\documentclass[lettersize,journal]{IEEEtran}
\usepackage{amsmath,amsfonts}
\usepackage{algorithmic}
\usepackage{algorithm}
\usepackage{array}
\usepackage[caption=false,font=normalsize,labelfont=sf,textfont=sf]{subfig}
\usepackage{textcomp}
\usepackage{stfloats}
\usepackage{url}
\usepackage{verbatim}
\usepackage{graphicx}
\usepackage{cite}
\usepackage{booktabs}
\begin{document}

\title{SparseMem: LLM-Free Sparse Retrieval for\\ Long-Term Conversational Agent Memory}

\author{Zhizhuo~Yin, Yuyang~Wang,~\IEEEmembership{Member,~IEEE,} and Pan~Hui,~\IEEEmembership{Fellow,~IEEE}
\thanks{Z. Yin, Y. Wang, and P. Hui are with The Hong Kong University of Science and Technology (Guangzhou), Guangzhou, China (\mbox{e-mail}: \mbox{zyin190@connect.hkust-gz.edu.cn}; \mbox{yuyangwang@hkust-gz.edu.cn}; \mbox{panhui@ust.hk}). Corresponding authors: Yuyang Wang and Pan Hui.}
\thanks{Manuscript submitted to the Special Issue on Agentic Data Engineering: Foundations, Systems, and Applications.}}

\markboth{IEEE Transactions on Knowledge and Data Engineering}%
{Yin \MakeLowercase{\textit{et al.}}: SparseMem: LLM-Free Sparse Retrieval for Long-Term Conversational Agent Memory}

\IEEEpubid{0000--0000/00\$00.00~\copyright~2021 IEEE}

\maketitle

\begin{abstract}
Long-term memory for conversational agents can be formulated as retrieval under a budget, which selects evidence for a question from an extensive history. However, evidence is not always semantically similar to the question, so retrieval requires both semantic and structural information, including long-range relations between topically related turns and local relations between neighboring turns. Existing methods generally extract high-quality structural information with large language models (LLMs) at high cost, whereas efficient alternatives based on dense similarity or keywords miss much indirect evidence. To address this problem, we propose SparseMem, which builds semantic and structural memory from shared learned sparse representations without LLM calls. It encodes each turn as sparsely weighted semantic units that support semantic matching and expose structure: shared units capture long-range relations, while complementary units in neighboring turns capture local relations. Associative retrieval and local contextual matching exploit these relations to recover indirect evidence, which is organized within the budget. Experiments demonstrate that SparseMem outperforms state-of-the-art memory methods on LoCoMo and BEAM 100K, with average relative gains of 9.4\% in evidence recall and 5.3\% in answer quality. It also performs comparably to them on LongMemEval. Meanwhile, it builds memory 150 to 3,600 times faster than LLM-based methods.
\end{abstract}


\section{Introduction}
\label{sec:intro}

\IEEEPARstart{L}{ong-term} memory enables conversational agents to answer questions from extensive histories that cannot be processed in full for every request. Zhang and Sun~\cite{agentmemrec2026} formalize agent memory as budgeted slate recommendation, in which the request is the user, the stored memories are the items and the context window is a slate of limited capacity. Following this formulation, we define long-term memory as \emph{retrieval under a budget}. Given a question and a conversation history, the memory selects the turns that provide the evidence for the answer and fit the input budget of the reader model.

However, evidence is not always semantically similar to the question. \emph{Semantic retrieval}, which ranks turns by vector similarity~\cite{zhong2024,chhikara2025mem0}, therefore often misses \emph{indirect evidence}, such as multi-hop evidence, which is connected to the question mainly through other turns. Consider \emph{Who shares Maya's hobby, and when does she go?} In one session, the user states that Maya goes bouldering after work and answers \emph{When does Maya go?} with \emph{Every Saturday}. In a later session, the user mentions that Leo joined a bouldering club. Semantic retrieval finds the turns that mention Maya, but neither the turn about Leo nor the reply. Such evidence is common: even with related terms added by a sparse encoder, 28\% of the evidence turns in LoCoMo~\cite{maharana2024locomo} and 62\% in BEAM 100K~\cite{tavakoli2025beam} contain none of the question's five most important terms. A memory therefore also requires \emph{structural retrieval}, which organizes elements of the history in a data structure, such as a graph~\cite{gutierrez2024hipporag} or a tree~\cite{sarthi2024raptor}, and follows its connections from the question to the evidence.

We call the relations behind these connections \emph{structural information} and distinguish two types. \emph{Long-range relations} connect topically related turns across the history and lead from the question to multi-hop evidence, as Maya's hobby leads to Leo. \emph{Local relations} connect neighboring turns and serve retrieval in two ways. First, the context of a retrieved turn can itself be evidence, as \emph{When does Maya go?} leads to its reply. Second, expanding each turn with its preceding and following turns enlarges the semantic content that the question can match, so the reply is found through the name \emph{Maya}.

Existing methods face a trade-off between the quality and the cost of structural information. They generally extract it with a large language model (LLM): HippoRAG~\cite{gutierrez2024hipporag} connects phrases through relational triples, A-MEM~\cite{xu2025amem} links notes about each turn, and HyperMem~\cite{yue2026hypermem} groups memories at several levels. The extracted structure can be of high quality, and HippoRAG achieves the highest recall at 50 turns among our baselines on LoCoMo and BEAM 100K. However, the LLM must process the entire history, which requires at least 268 hours of serial LLM time on BEAM (Table~\ref{tab:beam_full}).
\IEEEpubidadjcol
Efficient alternatives need no LLM calls: SGMem~\cite{wu2025sgmem} links sentences close in a dense embedding space, and EdgeMem~\cite{cui2026edgemem} groups turns that share entities and keywords. In our experiments, however, both find less than half of the indirect evidence within 50 turns (Table~\ref{tab:indirect}). A key reason lies in the representation. Dense similarity indicates how close two turns are, but not which content they share or lack, whereas keywords capture such content only when expressed in the same words.

Learned sparse representations address both limitations. A sparse encoder~\cite{formal2026sparseup} describes a text by a small set of weighted vocabulary terms, including related terms absent from the text, such as \emph{climb} for a turn about bouldering. Since each active term identifies an element of the content, we treat it as a \emph{semantic unit}. The vectors of all turns, arranged in conversation order, form one sparse matrix that contains both semantic and structural information. Its product with the question vector gives the semantic match of each turn. Its columns reveal shared units, such as \emph{bouldering}, and thus long-range relations. Its adjacent rows reveal complementary units, such as \emph{Maya}, which the question \emph{When does Maya go?} supplies to its reply, and thus local relations. The recurrence of words has long been used to divide a text into topics~\cite{ghinassi2024recent}. Whereas learned sparse vectors have mainly been used to match queries with documents, and links between them to accelerate this search~\cite{bruch2024seismicwave}, we use them to structure a memory.

\begin{figure*}[!t]
\centering
\includegraphics[width=\textwidth]{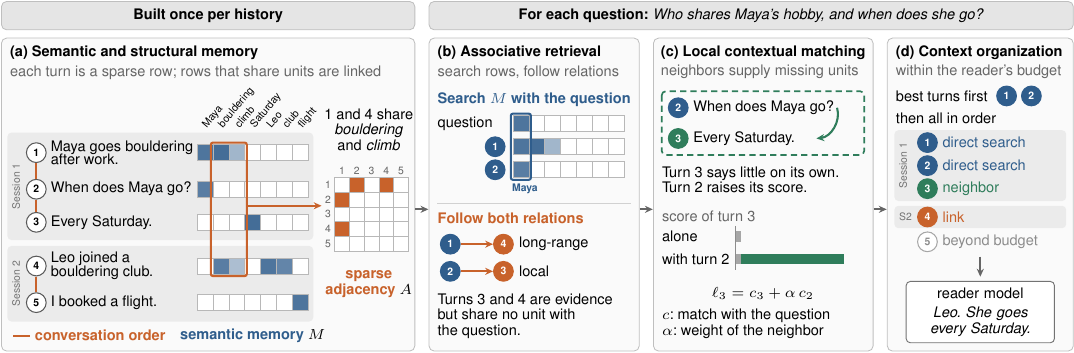}
\caption{SparseMem on an example question. (a)~A sparse encoder maps each turn to a row of weighted semantic units, including related ones such as \emph{climb}. The rows form the semantic memory $M$. The sparse adjacency $A$ and the conversation order form the structural memory. (b)~The question matches turns 1 and 2. A long-range relation in $A$ links turns 1 and 4, and a local relation links turns 2 and 3. (c)~Turn 3 shares no unit with the question, so it borrows from the match of the turn before it. (d)~The reader sees the best turns first, then all selected turns in order. Colors indicate the main signal for each turn.}
\label{fig:workflow}
\end{figure*}

Based on this observation, we propose SparseMem (Fig.~\ref{fig:workflow}), which builds semantic and structural memory from one sparse representation without LLM calls. The sparse matrix is the \emph{semantic memory}, while the conversation order and a \emph{sparse adjacency}, which links turns that share distinctive units, form the \emph{structural memory}. Given a question, structural retrieval recovers indirect evidence in two steps. \emph{Associative retrieval} starts from the best semantic matches and follows long-range relations to multi-hop evidence and local relations to nearby turns. \emph{Local contextual matching} then scores each turn jointly with its neighbors. Finally, \emph{context organization} arranges the highest-ranked turns within the budget by session and time.

The contributions of this paper are as follows.
\begin{itemize}
\item We propose that learned sparse representations expose structural information: shared units capture long-range relations, and complementary units of neighboring turns capture local relations (Sections~\ref{sec:events} and~\ref{sec:ablation}).
\item We propose SparseMem, an LLM-free method that builds both memories from one sparse representation and combines them through associative retrieval, local contextual matching and context organization (Section~\ref{sec:method}).
\item We evaluate SparseMem on three benchmarks. On LoCoMo and BEAM 100K, it finds most of the indirect evidence within 50 turns and outperforms state-of-the-art memory methods. It performs comparably to them on LongMemEval~\cite{wu2024longmemeval} and builds memory orders of magnitude faster than LLM-based methods (Section~\ref{sec:experiments}).
\end{itemize}

\section{Related Work}
\label{sec:related}

\subsection{Memory as Retrieval under a Budget}

Early work on long conversations summarized earlier sessions~\cite{xu2022goldfish} or revised stored facts as the user's situation changed~\cite{bae2022keep}. Later systems gave agents a persistent store~\cite{zhang2024memorysurvey}. Generative Agents~\cite{park2023} ranks observations by recency, importance and relevance, and MemGPT~\cite{packer2023memgpt} lets the model move information between its context and external storage. MemoryBank~\cite{zhong2024} and Mem0~\cite{chhikara2025mem0} find stored items through semantic retrieval. The database community now studies such memory as a data management workload~\cite{orogat2026memorydb,li2026agenticmemory,wu2026memoryera}, and VikingMem~\cite{fu2026vikingmem} manages the extraction, life cycle and retrieval of memories in one system.

AgentMemRec~\cite{agentmemrec2026} casts this workload as budgeted slate recommendation and selects turns without LLM calls by fusing lexical and dense search and applying a learned ranker, which scores a turn by its own features and its match to the question. SmartSearch~\cite{derehag2026smartsearch} also searches the raw conversation. It matches entities, follows them to further turns and reranks the results with neural models. We adopt the budgeted view of AgentMemRec and add structural retrieval, which finds indirect evidence through its relations to other turns.

\subsection{Structure for Memory}

Structural retrieval reaches indirect evidence through graphs or trees~\cite{peng2024graphrag}, most of which are built with an LLM. GraphRAG~\cite{edge2024graphrag} and LightRAG~\cite{guo2024lightrag} extract entities and relations, while RAPTOR~\cite{sarthi2024raptor} builds a tree of recursive summaries. HippoRAG~\cite{gutierrez2024hipporag} and its successor~\cite{gutierrez2025} spread activation from the query over extracted phrases. Agent memories have adopted similar structures. Graphiti~\cite{rasmussen2025zep}, the graph engine of Zep, records temporal relations, A-MEM~\cite{xu2025amem} connects notes, MAGMA~\cite{jiang2026magma} traverses multiple views of a conversation, and HyperMem~\cite{yue2026hypermem} groups memories at several levels. LiCoMemory~\cite{huang2025licomemory} organizes entities and relations in a lightweight hierarchy, and Synapse~\cite{jiang2026synapse} spreads activation over episodes and concepts. Extracting this structure requires repeated LLM calls, whose number grows with the history. A controlled comparison~\cite{zhou2026explicit} finds that some LLM-built memories lose evidence during extraction and others fail to retrieve it.

Other methods build the structure without an LLM. LinearRAG~\cite{zhuang2025linearrag} and SPRIG~\cite{wang2025sprig} link passages through recognized entities. For conversations, SGMem~\cite{wu2025sgmem} connects each sentence to the most similar ones in a dense embedding space. EdgeMem~\cite{cui2026edgemem} groups turns by the entities and keywords they contain, by date and by session, and opens the groups whose keys appear in the question, favoring keys that occur in few turns. Zero-Mem~\cite{xiao2026zeromem} covers both long-range and local relations, but with separate components: an entity graph for the former, a temporal hierarchy for the latter, and lexical and dense indexes for search. SparseMem instead obtains both types of relations from the sparse matrix that it also uses for search. Since basic settings also drive differences between memories~\cite{hu2026memorygraphs}, our ablation of structural information keeps the turns, the encoder and the reader fixed.

\subsection{Learned Sparse Representations}

Learned sparse retrievers such as SPLADE~\cite{formal2021splade,formal2021spladev2} predict weights over a vocabulary, which combines the term matching of BM25~\cite{robertson2009bm25} with learned expansion. Nguyen et al.~\cite{nguyen2023lsr} place these models in a common framework. SparseUp~\cite{formal2026sparseup}, the encoder we use, limits the number of vocabulary terms that each token can activate. CoSPLADE~\cite{lehai2023cosplade} adapts sparse retrieval to conversational search by encoding earlier turns into the query. On BEAM~\cite{tavakoli2025beam}, SPLADE gives a memory system a small average gain over a dense retriever. In all of this work, the vectors serve to match a query with a document.

Links between documents have also been used to improve search. Spreading activation~\cite{crestani1997spreading} reaches related items through associations, and adaptive reranking~\cite{macavaney2022gar} follows a graph of similar documents to candidates that the first stage missed. SeismicWave~\cite{bruch2024seismicwave} adds a nearest-neighbor graph to an index of learned sparse vectors, which brings fast approximate search closer to the exact result. SparseMem uses sparse vectors to give a memory its structure. Shared units reveal long-range relations, complementary units of neighboring turns reveal local relations, and both lead to indirect evidence.

\section{SparseMem}
\label{sec:method}

Let a conversation history $H$ contain $N$ turns, each stored with its text, speaker, session and date. Given a question $q$ and the input budget $B$ of the reader model, the memory selects the turns that retain as much evidence as possible,
\begin{equation}
 \max_{T\subseteq H,\;L(T)\leq B}\;
 \mathbb{E}\!\left[\,|T\cap G_q|\mid q,H\right],
 \label{eq:budget}
\end{equation}
where $G_q$ is the set of source turns, which hold the evidence for $q$, and $L(T)$ is the length of $T$ in turns or tokens. This objective follows the budgeted slate recommendation of Zhang and Sun~\cite{agentmemrec2026}. The source turns are unknown at query time, so SparseMem estimates the relevance of every turn. Since indirect evidence is reached through other turns, the estimate combines semantic matching with structural information.

Before any question arrives, SparseMem derives a semantic memory and a structural memory from one sparse representation (Section~\ref{sec:events}). At query time, structural retrieval finds indirect evidence through associative retrieval (Section~\ref{sec:retrieval}) and local contextual matching (Section~\ref{sec:local-matching}), and context organization selects and arranges the evidence within the budget (Section~\ref{sec:organization}). Fig.~\ref{fig:workflow} shows an example, and Algorithm~\ref{alg:sparsemem} summarizes the procedure.

\subsection{Semantic and Structural Memory}
\label{sec:events}

{\bf Semantic memory.} A learned sparse encoder maps turn $i$ to a nonnegative vector $m_i$ of activations over $d$ semantic units, the terms of its vocabulary. The active units of the turn, those with $m_{it}>0$, include related ones that its text does not mention. The rows $m_i$, in conversation order, form the semantic memory $M\in\mathbb{R}_{\geq 0}^{N\times d}$. The same encoder maps the question to a vector over the same units, also written $q$. Let $f_t$ be the number of turns with $m_{it}>0$ and $w_t$ the inverse document frequency (IDF)~\cite{sparckjones1972idf} of unit $t$. A question matches a turn with the score
\begin{align}
 w_t &= 1+\log\frac{N+1}{f_t+1}, \nonumber\\
 \mu_{\eta,\nu}(q,m_i) &= \frac{\sum_{t} w_t^{\eta}\,q_t\,m_{it}}{\bigl\lVert w^{\eta/2}\odot m_i\bigr\rVert_2^{\nu}} ,
 \label{eq:match}
\end{align}
where $\eta$ sets the strength of the IDF weights and $\nu$ the strength of length normalization.

{\bf Structural memory.} The same matrix also contains the structural information. Each column of $M$ lists the turns that share a unit, which reveals long-range relations. Adjacent rows contain complementary units, those that a neighbor has and a turn lacks, which reveal local relations. In the example of Section~\ref{sec:intro}, the turns about Maya and Leo name different people, but \emph{bouldering} is active in both. Units shared by many turns carry little information about their subject, and units that occur in very few turns offer little support for a link. We therefore keep the distinctive units, those in a frequency band, and weight them by squared IDF,
\begin{equation}
 x_{it} = \mathbf{1}[m_{it}>0]\;\mathbf{1}[f_{\min}\leq f_t\leq f_{\max}]\;w_t^2 .
 \label{eq:band}
\end{equation}
Scaling each nonzero row $x_i$ to length one gives $z_i$, and the rows $z_i$ form the matrix $Z$. Let $\mathcal{N}_k(i)$ contain the $k$ turns other than $i$ with the largest positive similarity $z_i^\top z_j$. These turns define the symmetric adjacency matrix $A\in\{0,1\}^{N\times N}$ with
\begin{equation}
 A_{ij}=\mathbf{1}\bigl[\,j\in\mathcal{N}_k(i)\;\lor\;i\in\mathcal{N}_k(j)\,\bigr].
 \label{eq:adjacency}
\end{equation}
We call $A$ the sparse adjacency. Its links ignore session boundaries, so the turn about Maya can connect to the one about Leo months later. Local relations follow directly from the conversation order of the rows. Let $\sigma_{ij}$ be one if turns $i$ and $j$ belong to the same session and zero otherwise. The sparse adjacency and the conversation order together form the structural memory.

{\bf Build cost.} A distinctive unit is active in at most $f_{\max}$ turns. The sparse product $ZZ^\top$ therefore needs at most $f_{\max}\,\mathrm{nnz}(Z)$ multiplications, where $\mathrm{nnz}(Z)$ counts the nonzero entries. For a bounded number of active units per turn, this cost grows linearly with the history. Neither memory needs an LLM.

\subsection{Associative Retrieval}
\label{sec:retrieval}

Indirect evidence may share no unit with the question but still be linked to a turn that does, or lie next to it. Associative retrieval therefore starts from the strongest matches in the semantic memory and follows both types of relations.

{\bf Seeds and support.} Let $s_i\in[0,1]$ be the match of the question with turn $i$ after min--max scaling over the history. Ranking the turns by $s_i$ alone is semantic retrieval, which we call direct search. The $n_s$ highest-ranked turns form the seed set $Q$, with weights $\bar{s}_j=s_j/\sum_{l\in Q}s_l$. The seeds pass their weight along long-range relations to their linked turns in $A$ and along local relations to nearby turns in the same session,
\begin{equation}
 g_i=\sum_{j\in Q}A_{ij}\,\bar{s}_j,\qquad
 p_i=\sum_{\substack{j\in Q\\ 1\leq|i-j|\leq R}}\sigma_{ij}\,\delta^{|i-j|-1}\,\bar{s}_j ,
 \label{eq:support_scores}
\end{equation}
where $g_i$ reaches multi-hop evidence in any session, while $p_i$ covers $R$ turns on each side of a seed with decay $\delta$.

{\bf Rank fusion.} Let $r_s$, $r_g$ and $r_p$ be the zero-based ranks under the three scores. We combine them by weighted reciprocal rank fusion~\cite{cormack2009rrf},
\begin{equation}
 F_i=\frac{1}{\kappa_1+r_s(i)}+\frac{\mathbf{1}[g_i>0]}{\kappa_1+r_g(i)}
     +\frac{\lambda_p\mathbf{1}[p_i>0]}{\kappa_1+r_p(i)}+\epsilon_i ,
 \label{eq:fusion}
\end{equation}
where $\kappa_1$ is the smoothing constant, $\lambda_p$ weights the nearby turns, and $\epsilon_i=\lambda_s s_i$ for the top $K$ turns of direct search, else zero. The $K$ turns with the largest $F_i$ receive ranks $r_F$.

{\bf Associative prior.} A second fusion adds an auxiliary ranking $r_a$. In conversations with an assistant, $r_a(i)$ is the rank $r_F$ of the turn paired with $i$, so a turn and its reply support each other. In other conversations, $r_a$ orders the turns by the match between the question and their own text. This gives
\begin{equation}
 h_i=\frac{1}{\kappa_2+r_F(i)}+\frac{\lambda_a}{\kappa_2+r_a(i)} ,
 \label{eq:second_fusion}
\end{equation}
where a turn missing from a list receives no contribution from it. If turn $i$ has rank $r_h(i)$ among the $K$ largest values of $h$, its prior is $\pi_i=\kappa_2/(\kappa_2+r_h(i))$. All other turns have $\pi_i=0$.

\subsection{Local Contextual Matching}
\label{sec:local-matching}

Shared units cannot reveal evidence that lacks them. In the example of Section~\ref{sec:intro}, the reply \emph{Every Saturday} shares no unit with the question, but the turn before it contains the complementary unit \emph{Maya}. Local contextual matching, or contextual matching for short, therefore uses local relations a second time: it expands every turn with its neighbors and scores it again. Recent studies improve passage retrieval by encoding each passage with its surrounding text~\cite{gunther2024late,conti2025context}, and we apply this principle to the turns of a conversation.

Let $c_i$ be the content score of turn $i$, the match of the question (Eq.~\ref{eq:match}) with a window of consecutive turns centered on $i$, scaled to a maximum of one. Windows stay within a session. Let $\mathcal{W}(i)$ contain the neighbors of $i$, the turns just before and after it in its session. We compute
\begin{align}
 \ell_i &= c_i+\alpha\max_{j\in \mathcal{W}(i)}c_j, \nonumber\\
 y_i &= \Bigl(\frac{\ell_i}{\max_j \ell_j}+\gamma\,\pi_i\Bigr)
        \bigl(1-\beta(1-\rho_i)\bigr)+\lambda_\tau\,\tau_i .
 \label{eq:context_score}
\end{align}
The weight $\alpha$ controls how much a turn borrows from its neighbors, and $\gamma$ carries the evidence found by associative retrieval. The indicator $\rho_i$ is one if turn $i$ comes from the speaker whose statements the question concerns, which is the user in conversations with an assistant, and $\beta$ discounts the other turns. If the question does not single out a speaker, $\rho_i$ is one for every turn. The last term, with weight $\lambda_\tau$, favors turns whose date is close to a date in the question. The closeness $\tau_i\in[0,1]$ decays exponentially with the days between the two and is zero when the question names no date.

Because $\ell_i$ is defined for every turn, indirect evidence that associative retrieval missed can still be recovered. The $K$ turns with the highest $y_i$ form the candidate pool $P_q$. Turns and windows are encoded when the memory is built, so only the question is encoded at query time.

\begin{algorithm}[!t]
\caption{SparseMem}
\label{alg:sparsemem}
\begin{algorithmic}[1]
\item[] \textbf{Building} (history of $N$ turns)
\STATE encode the turns into $M$ and their windows
\STATE $Z\gets$ band-limited, normalized $M$ \COMMENT{Eq.~\ref{eq:band}}
\STATE $A\gets$ $k$ most similar turns in $ZZ^\top$, symmetrized \COMMENT{Eq.~\ref{eq:adjacency}}
\item[] \textbf{Search} (question, budget $B$)
\STATE $s\gets$ match of the question with $M$; $Q\gets$ top $n_s$ turns
\STATE $g,p\gets$ support of $Q$ through $A$ and nearby turns \COMMENT{Eq.~\ref{eq:support_scores}}
\STATE $\pi\gets$ prior from the fused ranking \COMMENT{Eqs.~\ref{eq:fusion}, \ref{eq:second_fusion}}
\STATE $c\gets$ match of the question with every window
\STATE $y\gets$ contextual score from $c$ and $\pi$ \COMMENT{Eq.~\ref{eq:context_score}}
\STATE $P_q\gets$ top $K$ turns by $y$
\STATE $T\gets$ turns of $P_q$ in rank order while $L(T)\leq B$ \COMMENT{Eq.~\ref{eq:budget}}
\RETURN top $n_f$ turns of $T$, then $T$ grouped by session
\end{algorithmic}
\end{algorithm}

\subsection{Context Organization}
\label{sec:organization}

{\bf Selecting evidence.} The score $y_i$ serves as the estimate of relevance in Eq.~\ref{eq:budget}. We admit turns from $P_q$ in rank order until the budget is exhausted.

{\bf Presenting evidence.} An input sorted by relevance separates statements that belong together and hides changes over time. Suppose Leo later mentions that he quit the club. The reader can give the current answer only if it sees that he joined before he quit. We therefore group the selected turns by session, keep their original order within it and show its date. Readers also use evidence less reliably when it sits in the middle of a long input~\cite{liu2024}. The $n_f$ highest-ranked turns are thus shown first, followed by all selected turns.

\section{Experiments}
\label{sec:experiments}

In this section, we evaluate SparseMem\footnote{We have attached our code in the supplementary files and will release it upon acceptance.} by answering the following research questions:
\begin{itemize}
\item RQ1: Does SparseMem outperform state-of-the-art memory methods in answer quality and evidence recall?
\item RQ2: Does structural retrieval find indirect evidence, how do the components and sparse representation contribute, and does the design generalize to other encoders?
\item RQ3: How does it perform on extremely long contexts?
\item RQ4: How efficiently does it build, search and update?
\end{itemize}

\begin{table}[!t]
\centering
\caption{Statistics of the datasets. Retrieval questions are those with annotated evidence.}
\label{tab:datasets}
\begin{tabular*}{\columnwidth}{@{\extracolsep{\fill}}lrrrr@{}}
\toprule
& & Turns per & \multicolumn{2}{c}{Questions} \\
\cmidrule(lr){4-5}
Dataset & Histories & history & Retrieval & QA \\
\midrule
LoCoMo & 10 & 588 & 1,977 & 1,531 \\
LongMemEval-S & 500 & 494 & 470 & 500 \\
LongMemEval-M & 500 & 4,894 & 470 & 500 \\
BEAM 100K & 20 & 287 & 354 & 400 \\
BEAM 500K & 35 & 1,087 & 626 & 700 \\
BEAM 1M & 35 & 2,034 & 579 & 700 \\
BEAM 10M & 10 & 20,870 & 176 & 200 \\
\bottomrule
\end{tabular*}
\end{table}
\begin{table}[!t]
\centering
\caption{Settings of SparseMem. Link counts apply before symmetrization.}
\label{tab:config}
\begin{tabular*}{\columnwidth}{@{\extracolsep{\fill}}lcc@{}}
\toprule
Setting & LoCoMo & BEAM \\
\midrule
Frequency band $[f_{\min},f_{\max}]$ & \multicolumn{2}{c}{$[4,50]$ turns} \\
Links per turn $k$ & \multicolumn{2}{c}{10} \\
Seeds $n_s$ / pool size $K$ & \multicolumn{2}{c}{20 / 150 turns} \\
Nearby turns $R$ / decay $\delta$ & \multicolumn{2}{c}{3 / 0.5} \\
Fusion constants $\kappa_1$, $\kappa_2$ & \multicolumn{2}{c}{60, 21} \\
Fusion weights $\lambda_p$, $\lambda_s$, $\lambda_a$ & \multicolumn{2}{c}{0.5, 0.005, 0.5} \\
\midrule
Matching window & 3 and 5 turns & Single turn \\
$(\eta,\nu)$ for $s_i$ & $(1,1)$ & $(0,0)$ \\
$(\eta,\nu)$ for $c_i$ & $(0.5,0.5)$ & $(1,1)$ \\
Neighbor weight $\alpha$ & 0.95 & 0.80 \\
Prior weight $\gamma$ & 0.25 & 0.40 \\
Speaker weight $\beta$ & 0.20 & 0.45 \\
Date weight $\lambda_\tau$ & 0.55 & 0 \\
Reader budget $B$ & 50 turns & 30 user turns \\
Turns shown first $n_f$ & \multicolumn{2}{c}{10} \\
\bottomrule
\end{tabular*}
\end{table}
\begin{table*}[!t]
\centering
\caption{Answer quality with one generation and one judgment per question. LoCoMo averages over 1,531 answerable questions and BEAM 100K over 400, 40 per category. SparseMem reads 50 dated turns on LoCoMo and 30 dated user turns on BEAM. The BEAM columns are abstention, contradiction resolution, event ordering, information extraction, instruction following, knowledge update, multi-session reasoning, preference following, summarization and temporal reasoning.}
\label{tab:overall_answers}
\begin{tabular*}{\textwidth}{@{\extracolsep{\fill}}lccccc@{}}
\toprule
Method & Multi-hop & Temporal & Open-domain & Single-hop & Overall \\
\midrule
MemoryBank (2024) & 0.330 & 0.621 & 0.375 & 0.475 & 0.473 \\
HippoRAG (2024) & 0.566 & 0.678 & \textbf{0.519} & 0.711 & 0.666 \\
Graphiti (2025) & 0.491 & 0.647 & 0.364 & 0.537 & 0.542 \\
A-MEM (2025) & 0.409 & 0.607 & 0.369 & 0.529 & 0.514 \\
Mem0 (2025) & 0.547 & 0.281 & 0.413 & 0.696 & 0.566 \\
LIGHT (2025) & 0.540 & 0.516 & 0.384 & 0.682 & 0.604 \\
SGMem (2025) & 0.538 & 0.668 & 0.449 & 0.689 & 0.643 \\
MAGMA (2026) & 0.485 & 0.683 & 0.409 & 0.698 & 0.639 \\
HyperMem (2026) & \underline{0.643} & \underline{0.791} & \underline{0.506} & 0.790 & \underline{0.746} \\
AgentMemRec (2026) & 0.623 & 0.611 & 0.485 & \underline{0.803} & 0.711 \\
EdgeMem (2026) & 0.459 & 0.664 & 0.378 & 0.768 & 0.667 \\
\midrule
SparseMem & \textbf{0.654} & \textbf{0.793} & 0.497 & \textbf{0.854} & \textbf{0.784} \\
\bottomrule
\end{tabular*}
\par\bigskip
\begin{tabular*}{\textwidth}{@{\extracolsep{\fill}}lccccccccccc@{}}
\toprule
Method & Abs. & CR & EO & IE & IF & KU & MSR & PF & Sum. & TR & Overall \\
\midrule
MemoryBank (2024) & 0.550 & \textbf{0.415} & 0.200 & 0.588 & 0.548 & 0.740 & \textbf{0.675} & 0.640 & 0.510 & 0.325 & 0.519 \\
HippoRAG (2024) & 0.400 & 0.325 & 0.250 & 0.753 & 0.585 & 0.740 & 0.598 & 0.715 & 0.545 & \underline{0.553} & 0.546 \\
Graphiti (2025) & \textbf{0.605} & 0.195 & 0.175 & 0.663 & 0.470 & 0.580 & 0.525 & 0.725 & 0.455 & 0.425 & 0.482 \\
A-MEM (2025) & \underline{0.555} & 0.380 & 0.230 & 0.763 & \underline{0.630} & 0.705 & 0.645 & 0.725 & 0.528 & 0.430 & \underline{0.559} \\
Mem0 (2025) & 0.500 & 0.155 & 0.220 & 0.738 & \underline{0.630} & \textbf{0.783} & 0.628 & 0.735 & 0.535 & 0.520 & 0.544 \\
LIGHT (2025) & 0.475 & 0.325 & 0.140 & 0.783 & \textbf{0.635} & \underline{0.755} & 0.663 & 0.668 & 0.563 & 0.543 & 0.555 \\
SGMem (2025) & 0.325 & 0.370 & 0.175 & 0.760 & 0.505 & 0.680 & 0.600 & 0.708 & 0.575 & 0.525 & 0.522 \\
MAGMA (2026) & 0.380 & \underline{0.410} & 0.165 & 0.718 & 0.555 & 0.745 & 0.645 & 0.690 & 0.600 & 0.540 & 0.545 \\
HyperMem (2026) & 0.405 & 0.355 & \underline{0.260} & \underline{0.785} & 0.580 & 0.735 & 0.590 & \underline{0.750} & \underline{0.635} & 0.485 & 0.558 \\
AgentMemRec (2026) & 0.390 & 0.355 & 0.225 & \textbf{0.810} & 0.628 & 0.685 & 0.630 & 0.715 & 0.593 & 0.495 & 0.553 \\
EdgeMem (2026) & 0.515 & 0.370 & 0.095 & 0.700 & 0.530 & 0.720 & \underline{0.670} & 0.595 & 0.503 & 0.505 & 0.520 \\
\midrule
SparseMem & 0.405 & 0.315 & \textbf{0.330} & 0.760 & 0.620 & 0.750 & 0.663 & \textbf{0.783} & \textbf{0.658} & \textbf{0.615} & \textbf{0.590} \\
\bottomrule
\end{tabular*}
\end{table*}

\begin{table*}[!t]
\centering
\caption{Source retrieval before context organization. Recall is averaged over 1,977 LoCoMo questions and pooled over 1,051 sources for 354 BEAM 100K questions. MRR uses the first hit per question. The user filter applies only when assembling the reader input.}
\label{tab:retrieval_main}
\begin{tabular*}{\textwidth}{@{\extracolsep{\fill}}lcccccccccc@{}}
\toprule
& \multicolumn{5}{c}{LoCoMo} & \multicolumn{5}{c}{BEAM 100K} \\
\cmidrule(lr){2-6}\cmidrule(lr){7-11}
Method & R@30 & R@50 & R@100 & R@150 & MRR@150 & R@30 & R@50 & R@100 & R@150 & MRR@150 \\
\midrule
MemoryBank (2024) & 0.590 & 0.676 & 0.788 & 0.854 & 0.226 & 0.478 & 0.568 & 0.719 & 0.821 & 0.405 \\
HippoRAG (2024) & \underline{0.869} & \underline{0.901} & \underline{0.935} & \underline{0.951} & \underline{0.514} & \underline{0.579} & \underline{0.661} & 0.803 & 0.884 & 0.404 \\
Graphiti (2025) & 0.634 & 0.666 & 0.709 & 0.732 & 0.411 & 0.344 & 0.431 & 0.539 & 0.556 & 0.274 \\
A-MEM (2025) & 0.681 & 0.744 & 0.845 & 0.886 & 0.344 & 0.510 & 0.600 & 0.738 & 0.840 & 0.422 \\
Mem0 (2025) & 0.735 & 0.783 & 0.851 & 0.877 & 0.419 & 0.439 & 0.530 & 0.678 & 0.692 & 0.263 \\
LIGHT (2025) & 0.678 & 0.750 & 0.841 & 0.892 & 0.299 & 0.489 & 0.571 & 0.691 & 0.742 & 0.417 \\
SGMem (2025) & 0.616 & 0.684 & 0.763 & 0.816 & 0.317 & 0.413 & 0.503 & 0.637 & 0.752 & 0.377 \\
MAGMA (2026) & 0.693 & 0.754 & 0.848 & 0.917 & 0.403 & 0.379 & 0.487 & 0.686 & 0.818 & 0.328 \\
HyperMem (2026) & 0.743 & 0.812 & 0.886 & 0.926 & 0.221 & 0.571 & 0.656 & \underline{0.807} & \underline{0.889} & 0.394 \\
AgentMemRec (2026) & 0.832 & 0.868 & 0.901 & 0.916 & 0.504 & 0.549 & 0.636 & 0.731 & 0.812 & \underline{0.462} \\
EdgeMem (2026) & 0.801 & 0.833 & 0.875 & 0.903 & 0.416 & 0.431 & 0.525 & 0.679 & 0.789 & 0.341 \\
\midrule
SparseMem & \textbf{0.944} & \textbf{0.964} & \textbf{0.980} & \textbf{0.990} & \textbf{0.642} & \textbf{0.638} & \textbf{0.754} & \textbf{0.853} & \textbf{0.925} & \textbf{0.611} \\
\bottomrule
\end{tabular*}
\end{table*}

\begin{table*}[!t]
\centering
\caption{LongMemEval recall on the 470 answerable questions and QA accuracy on all 500. \mbox{GPT-4o mini} reads the top 20 turns from either speaker chronologically, or the input of AgentMemRec and EdgeMem. \mbox{GPT-4.1 mini} applies the benchmark rubrics.}
\label{tab:longmemeval}
\begin{tabular*}{\textwidth}{@{\extracolsep{\fill}}lcccccccc@{}}
\toprule
& \multicolumn{4}{c}{LongMemEval-S} & \multicolumn{4}{c}{LongMemEval-M} \\
\cmidrule(lr){2-5}\cmidrule(lr){6-9}
Method & R@20 & R@30 & R@50 & QA & R@20 & R@30 & R@50 & QA \\
\midrule
BM25 & 0.821 & 0.852 & 0.883 & 0.680 & 0.722 & 0.739 & 0.765 & 0.606 \\
MemoryBank (2024) & 0.806 & 0.861 & 0.913 & 0.668 & 0.616 & 0.670 & 0.731 & 0.536 \\
SGMem (2025) & 0.901 & 0.933 & 0.968 & 0.726 & 0.772 & 0.802 & 0.846 & 0.628 \\
AgentMemRec (2026) & \underline{0.974} & \textbf{0.991} & \underline{0.994} & \underline{0.776} & \textbf{0.913} & \underline{0.927} & \underline{0.940} & \underline{0.704} \\
EdgeMem (2026) & 0.831 & 0.877 & 0.921 & 0.654 & 0.739 & 0.788 & 0.825 & 0.622 \\
\midrule
SparseMem & \textbf{0.981} & \underline{0.990} & \textbf{0.997} & \textbf{0.780} & \underline{0.910} & \textbf{0.944} & \textbf{0.971} & \textbf{0.714} \\
\bottomrule
\end{tabular*}
\end{table*}

\begin{table*}[!t]
\centering
\caption{Ablation of the proposed components. Without structural information, neither type of relation is used and each turn is matched alone. Without associative retrieval, turns are ranked by contextual matching alone. Without contextual matching, the ranking of associative retrieval goes directly to context organization. Without organization, the reader receives the same turns in relevance order. QA is the mean answer score. $^\dagger$~marks values significantly below the full system ($p<0.05$).}
\label{tab:ablations}
\begin{tabular*}{\textwidth}{@{\extracolsep{\fill}}lcccccccccc@{}}
\toprule
& \multicolumn{5}{c}{LoCoMo} & \multicolumn{5}{c}{BEAM 100K} \\
\cmidrule(lr){2-6}\cmidrule(lr){7-11}
Method & R@30 & MRR@150 & R@50 & Ind.@50 & QA & R@30 & MRR@150 & R@50 & Ind.@50 & QA \\
\midrule
Full SparseMem & \textbf{0.944} & 0.642 & \textbf{0.964} & \textbf{0.741} & \textbf{0.784} & \textbf{0.638} & 0.611 & \textbf{0.754} & \textbf{0.629} & 0.590 \\
\midrule
w/o structural information & 0.899\rlap{$^\dagger$} & \textbf{0.660} & 0.925\rlap{$^\dagger$} & 0.614\rlap{$^\dagger$} & 0.777 & 0.622 & \textbf{0.632} & 0.700\rlap{$^\dagger$} & 0.545\rlap{$^\dagger$} & 0.572 \\
w/o associative retrieval & \textbf{0.944} & 0.642 & 0.960\rlap{$^\dagger$} & 0.736 & 0.779 & 0.600\rlap{$^\dagger$} & 0.601 & 0.676\rlap{$^\dagger$} & 0.527\rlap{$^\dagger$} & \textbf{0.594} \\
w/o contextual matching & 0.863\rlap{$^\dagger$} & 0.428\rlap{$^\dagger$} & 0.910\rlap{$^\dagger$} & 0.585\rlap{$^\dagger$} & 0.768\rlap{$^\dagger$} & 0.559\rlap{$^\dagger$} & 0.357\rlap{$^\dagger$} & 0.661\rlap{$^\dagger$} & 0.499\rlap{$^\dagger$} & 0.588 \\
w/o organization & \textbf{0.944} & 0.642 & \textbf{0.964} & \textbf{0.741} & 0.762\rlap{$^\dagger$} & \textbf{0.638} & 0.611 & \textbf{0.754} & \textbf{0.629} & 0.575 \\
\bottomrule
\end{tabular*}
\end{table*}

\begin{table*}[!t]
\centering
\caption{Contribution of the sparse representation. Rows above SparseMem use direct search. All share the reader budget and format.}
\label{tab:representation}
\begin{tabular*}{\textwidth}{@{\extracolsep{\fill}}lcccccccccc@{}}
\toprule
& \multicolumn{5}{c}{LoCoMo} & \multicolumn{5}{c}{BEAM 100K} \\
\cmidrule(lr){2-6}\cmidrule(lr){7-11}
Method & R@30 & R@50 & R@150 & MRR@150 & QA & R@30 & R@50 & R@150 & MRR@150 & QA \\
\midrule
BM25 (lexical) & 0.645 & 0.692 & 0.781 & 0.398 & 0.670 & 0.369 & 0.438 & 0.709 & 0.352 & 0.572 \\
BGE-M3 (dense) & 0.737 & 0.798 & 0.895 & 0.423 & 0.732 & 0.509 & 0.595 & 0.827 & \underline{0.434} & 0.580 \\
\midrule
SPLADE CoCondenser & 0.772 & 0.811 & 0.894 & 0.468 & 0.729 & 0.498 & 0.580 & 0.805 & 0.356 & \underline{0.583} \\
SPLADE v2 Distil & 0.731 & 0.775 & 0.872 & 0.431 & 0.719 & 0.487 & 0.576 & 0.794 & 0.416 & 0.571 \\
SPLADE v3 DistilBERT & 0.769 & 0.812 & 0.904 & 0.462 & 0.735 & 0.478 & 0.568 & 0.795 & 0.385 & 0.572 \\
SparseUp v1 & 0.833 & 0.864 & 0.931 & 0.539 & 0.746 & \underline{0.518} & 0.605 & \underline{0.835} & 0.394 & \underline{0.583} \\
SparseUp v2 & \underline{0.852} & \underline{0.880} & \underline{0.942} & \underline{0.571} & \underline{0.760} & 0.514 & \underline{0.610} & 0.826 & 0.402 & 0.574 \\
\midrule
SparseMem & \textbf{0.944} & \textbf{0.964} & \textbf{0.990} & \textbf{0.642} & \textbf{0.784} & \textbf{0.638} & \textbf{0.754} & \textbf{0.925} & \textbf{0.611} & \textbf{0.590} \\
\bottomrule
\end{tabular*}
\end{table*}

\subsection{Evaluation Setup}
\label{sec:setup}

\subsubsection{Datasets}
We use three public benchmarks for long-term conversational memory. Table~\ref{tab:datasets} summarizes their statistics.

LoCoMo~\cite{maharana2024locomo}\footnote{\url{https://github.com/snap-research/locomo}} contains 10 long conversations between two people. Its questions cover multi-hop, temporal, open-domain and single-hop reasoning. Of 1,986 questions, 1,977 have mappable sources for retrieval and 1,531 are answerable questions for QA.

LongMemEval~\cite{wu2024longmemeval}\footnote{\url{https://github.com/xiaowu0162/LongMemEval}} tests what an assistant remembers from a user's past sessions. Its S and M versions pair the same 500 questions with short and long histories.

BEAM~\cite{tavakoli2025beam}\footnote{\url{https://github.com/mohammadtavakoli78/BEAM}} contains 100 conversations between a user and an assistant at four lengths, from 100K to 10M tokens. Each conversation has 20 questions from ten categories. We compare all methods on BEAM 100K and use the 500K, 1M and 10M versions to test extremely long contexts.

\subsubsection{Evaluation Metrics}
We evaluate evidence retrieval with Recall@$n$ (R@$n$) and mean reciprocal rank (MRR@$n$). Recall@$n$ is the share of annotated source turns, or sources, that are among the top $n$ turns. LoCoMo and LongMemEval average it over questions, while BEAM pools hits and annotated sources across questions. MRR@$n$ uses the rank of the first source turn and assigns zero to a question with no hit by rank $n$. Ind.@$n$ is the recall of indirect evidence, pooled over all questions. Indirect evidence comprises the source turns that contain none of the five most important units of the question, measured by IDF-weighted activation.

We evaluate answer quality with an LLM judge that scores each answer in $[0,1]$ against the reference. GPT-4o mini judges LoCoMo, and GPT-4.1 mini judges BEAM and LongMemEval. The BEAM prompt provides six scoring anchors, and its references include ideal responses and summaries where applicable. For instruction and preference following, the reference consists of the rubric items for that question. LongMemEval reports accuracy under the rubrics of the benchmark.

We compare answer scores and recall with a two-sided paired sign-flip permutation test. It flips all questions from a history together, over 10 histories on LoCoMo and 20 on BEAM 100K. We apply Holm's correction across baselines or variants.

\subsubsection{Comparison Methods}
We compare SparseMem with eleven memory methods as baselines. The seven LLM-based methods call an LLM to build their memory:
\begin{itemize}
\item HippoRAG~\cite{gutierrez2024hipporag} extracts phrases and relations and spreads activation from the question over the resulting graph.
\item Graphiti~\cite{rasmussen2025zep} maintains a temporal knowledge graph.
\item A-MEM~\cite{xu2025amem} stores memories as linked notes.
\item Mem0~\cite{chhikara2025mem0} extracts facts and retrieves them by similarity.
\item LIGHT~\cite{tavakoli2025beam}, introduced with BEAM, combines episodic memory, working memory and a scratchpad.
\item MAGMA~\cite{jiang2026magma} traverses semantic, temporal, causal and entity graphs of the conversation.
\item HyperMem~\cite{yue2026hypermem} groups topics, episodes and facts in a hypergraph.
\end{itemize}
The other four build their memory without LLM calls:
\begin{itemize}
\item MemoryBank~\cite{zhong2024} retrieves stored memories by their similarity to the question.
\item SGMem~\cite{wu2025sgmem} links sentences close in a dense embedding space and ranks turns through this graph.
\item AgentMemRec~\cite{agentmemrec2026} fuses lexical and dense search and applies a learned ranker under a token budget.
\item EdgeMem~\cite{cui2026edgemem} groups turns by shared entities, keywords, dates and sessions and searches them lexically.
\end{itemize}

For the eight methods with public code, we run the official implementation and keep its original number of retrieved memories for the reader. Only for the recall comparison do we extend the returned ranking, in which a fact, note or episode counts as its source turns. We reimplement AgentMemRec, SGMem and EdgeMem with their published settings. The ranker of AgentMemRec is trained on evidence labels from 152 LongMemEval questions and applied unchanged to LoCoMo and BEAM. On LongMemEval, a second ranker trained on different questions scores those 152. Its reader receives the ranked turns that fit in 2,700 tokens, the budget used by its authors. SGMem uses its LongMemEval settings on BEAM and retrieves further sentences until the evaluated depth is reached. Its reader receives the top 20 turns with their dates and speakers. EdgeMem extends its search in the same way and gives its reader at most 18 turns. On BEAM 100K, we split HyperMem topics that exceed the model's input limit into consecutive parts for fact extraction. Graphiti and Mem0 use BGE-M3~\cite{chen2024m3}. With GPT-4.1 mini for structured extraction, Graphiti indexed 5,730 of 5,732 BEAM 100K turns.

\subsubsection{Implementation Details}
Table~\ref{tab:config} lists the settings of SparseMem. The upper part (Eqs.~\ref{eq:band}--\ref{eq:second_fusion}) is shared by all benchmarks, and the lower part (Eqs.~\ref{eq:match} and~\ref{eq:context_score}) follows the type of conversation. LoCoMo records daily conversations between two people in short turns (27 tokens on average), so we match windows of turns. In BEAM 100K, short user turns (67 tokens) alternate with long assistant turns (835), and a three-turn window around a user turn would be 96\% assistant text. We therefore match each turn alone and give less weight to neighbors and assistant turns. The reader receives only user turns, which hold 76\% of the sources in 7\% of the text. Assistant turns would add evidence, but in our tests their long text distracted the reader and lowered the answer score. The same retrieval settings serve all BEAM lengths and LongMemEval, which also has long assistant turns.

We encode turns and questions with SparseUp v2~\cite{formal2026sparseup}. On LoCoMo, $c_i$ combines three-turn windows (weight 0.6), the same windows matched with the question encoded as a document (0.2) and five-turn windows (0.2). For these matches, the encoder activates up to 24 units per token (default 12), with a logit threshold of 14 (default 18). A question that names one speaker is also matched in its first-person form, and the two matches are averaged. On BEAM, we remove formatting instructions from the question, and questions that ask for a summary keep the order given by $\pi_i$.

All methods use GPT-4o mini as the reader, which answers each question once. On LoCoMo and BEAM, the reader of SparseMem first sees the ten highest-ranked turns. All selected turns then follow, with LoCoMo sessions in the order of their highest-ranked turns and BEAM turns in chronological order. On LoCoMo, fixed rules resolve relative time expressions such as ``last week'' against the session date, and the resolved date is shown with the turn. We compared reader layouts and budgets of 20, 30 and 50 turns on LoCoMo and BEAM 100K. We remove generation annotations from the BEAM reader input.

We run the experiments on a server with an Intel Xeon Platinum 8375C CPU (32 cores), 256\,GB of memory and four NVIDIA RTX 5000 Ada GPUs with 32\,GB each. SparseMem is implemented in Python 3.9 with PyTorch 2.8. The reader and the judges are called through an API at temperature zero.

\subsection{Overall Comparison (RQ1)}
\label{sec:overall}

SparseMem surpasses the state-of-the-art memory methods in both answer quality and evidence recall on LoCoMo and BEAM and performs comparably to them on LongMemEval. Relative to the best baseline, recall at 30 turns is 8.6\% higher on LoCoMo and 10.2\% higher on BEAM 100K, and the answer score is 5.0\% and 5.5\% higher. Tables~\ref{tab:overall_answers} and~\ref{tab:retrieval_main} compare all eleven methods on LoCoMo and BEAM 100K. On LongMemEval (Table~\ref{tab:longmemeval}) and the longer versions of BEAM (Table~\ref{tab:beam_full}), we compare only the methods that build their memory without LLM calls because the others are too expensive and slow at this scale. For BEAM alone, a single method would need between a few hundred and two thousand hours of LLM time and up to billions of tokens.

SparseMem has the highest overall answer score on every dataset. Its lead is significant against all eleven methods on LoCoMo, against SGMem, EdgeMem, MemoryBank and Graphiti on BEAM 100K, and against every method compared on all 2,000 BEAM questions (adjusted $p<0.05$). Two kinds of retrieval explain why it finds more evidence than the baselines. The first is semantic retrieval with a learned sparse representation, which already recalls more LoCoMo evidence than every baseline except HippoRAG (Table~\ref{tab:representation}). The second is structural retrieval, which follows long-range relations across sessions and local relations between neighboring turns to indirect evidence. On BEAM 100K, direct search alone trails HippoRAG, HyperMem and AgentMemRec, but the full system leads, and structural information more than doubles its lead at 50 turns (Table~\ref{tab:ablations}).

On LoCoMo, SparseMem leads clearly on single-hop questions and shares the lead with HyperMem on multi-hop and temporal questions. A single-hop question depends on one turn, which may say little on its own. Contextual matching completes such turns and brings the largest gain in recall on this benchmark (Table~\ref{tab:ablations}). Multi-hop questions need several turns at once, some of which are connected to the question only through others. Structural information significantly raises the recall of such indirect evidence (Ind.@50). SparseMem and HyperMem also give the reader explicit dates for temporal questions. On open-domain questions, which ask for a judgment that the conversation does not state, HippoRAG and HyperMem are slightly but not significantly ahead.

On BEAM 100K, SparseMem has the highest score on event ordering, preference following, summarization and temporal reasoning. Event ordering and summarization draw on turns from the whole conversation and thus require high recall, but most sources in BEAM 100K are indirect evidence (Tables~\ref{tab:retrieval_main} and~\ref{tab:indirect}). Associative retrieval reaches sources that direct search ranks too low, and contextual matching recovers many more (Tables~\ref{tab:ablations} and~\ref{tab:representation}). HyperMem, which also links its memories but needs an LLM to do so, is second on event ordering, preference following and summarization. SparseMem is also close to the best method on instruction following, knowledge update and multi-session reasoning. On information extraction, SparseMem falls behind. Its reader receives only user turns on BEAM and thus lacks facts that only the assistant states. Abstention questions have no answer in the conversation, so higher recall does not help, and Graphiti, A-MEM and MemoryBank lead there with lower recall (Table~\ref{tab:retrieval_main}). On contradiction resolution, which requires the answer to point out conflicting statements, all methods score low, including SparseMem.

\begin{table}[!t]
\centering
\caption{Recall of indirect evidence within 50 turns (Ind.@50), over 784 sources on LoCoMo and 655 on BEAM 100K.}
\label{tab:indirect}
\begin{tabular*}{\columnwidth}{@{\extracolsep{\fill}}llcc@{}}
\toprule
Method & Structure built from & LoCoMo & BEAM 100K \\
\midrule
HippoRAG (2024) & LLM-extracted triples & \underline{0.594} & \underline{0.505} \\
SGMem (2025) & Dense similarity & 0.412 & 0.325 \\
EdgeMem (2026) & Entities and keywords & 0.463 & 0.354 \\
\midrule
SparseMem & Semantic units & \textbf{0.741} & \textbf{0.629} \\
\bottomrule
\end{tabular*}
\end{table}

\begin{table*}[!t]
\centering
\caption{Results on BEAM from 100K to 10M tokens (1,735 retrieval and 2,000 QA questions, 30 user turns for SparseMem), the serial LLM time and total input and output tokens that building the memory would need, and the average cost of SparseMem.}
\label{tab:beam_full}
\begin{tabular*}{\textwidth}{@{\extracolsep{\fill}}lrrrrrrrrrr@{}}
\toprule
& \multicolumn{2}{c}{100K} & \multicolumn{2}{c}{500K} & \multicolumn{2}{c}{1M} & \multicolumn{2}{c}{10M} & \multicolumn{2}{c}{All lengths} \\
\cmidrule(lr){2-3}\cmidrule(lr){4-5}\cmidrule(lr){6-7}\cmidrule(lr){8-9}\cmidrule(lr){10-11}
Method & R@30 & QA & R@30 & QA & R@30 & QA & R@30 & QA & R@30 & QA \\
\midrule
MemoryBank (2024) & 0.478 & 0.519 & 0.302 & 0.510 & 0.186 & 0.506 & 0.104 & 0.398 & 0.238 & 0.499 \\
SGMem (2025) & 0.413 & 0.522 & 0.241 & 0.533 & 0.173 & \underline{0.549} & 0.085 & 0.433 & 0.206 & 0.526 \\
AgentMemRec (2026) & \underline{0.549} & \underline{0.553} & \underline{0.374} & \underline{0.563} & \underline{0.230} & 0.547 & \underline{0.162} & \underline{0.452} & \underline{0.295} & \underline{0.544} \\
EdgeMem (2026) & 0.431 & 0.520 & 0.245 & 0.491 & 0.145 & 0.495 & 0.086 & 0.448 & 0.196 & 0.494 \\
\midrule
SparseMem & \textbf{0.638} & \textbf{0.590} & \textbf{0.430} & \textbf{0.570} & \textbf{0.301} & \textbf{0.576} & \textbf{0.200} & \textbf{0.457} & \textbf{0.359} & \textbf{0.565} \\
\midrule
LLM build & Hours & M tok. & Hours & M tok. & Hours & M tok. & Hours & M tok. & Hours & M tok. \\
\midrule
HippoRAG (2024) & 8.25 & 10.49 & 56.58 & 71.42 & 120.58 & 141.21 & 313.16 & 417.43 & 498.56 & 640.54 \\
Graphiti (2025) & 18.08 & 69.86 & 98.38 & 438.60 & 213.69 & 983.89 & 469.59 & 2,666.47 & 799.75 & 4,158.83 \\
A-MEM (2025) & 10.38 & 17.70 & 72.66 & 126.55 & 126.53 & 246.33 & 409.92 & 805.24 & 619.49 & 1,195.81 \\
Mem0 (2025) & 5.26 & 49.57 & 35.27 & 329.52 & 45.67 & 600.60 & 182.40 & 1,825.24 & 268.59 & 2,804.93 \\
LIGHT (2025) & 7.37 & 13.19 & 36.52 & 89.97 & 96.21 & 191.36 & 204.54 & 599.44 & 344.64 & 893.97 \\
MAGMA (2026) & 9.76 & 9.52 & 63.12 & 64.00 & 115.97 & 121.53 & 329.77 & 371.11 & 518.62 & 566.16 \\
HyperMem (2026) & 35.47 & 63.86 & 232.02 & 435.45 & 438.14 & 810.48 & 1,298.28 & 2,463.18 & 2,003.90 & 3,772.98 \\
\midrule
\multicolumn{11}{@{}l@{}}{SparseMem cost} \\
\midrule
Search per question (ms) & \multicolumn{2}{c}{17.6} & \multicolumn{2}{c}{19.0} & \multicolumn{2}{c}{18.2} & \multicolumn{2}{c}{26.2} & \multicolumn{2}{c}{19.2} \\
Memory per history (MB) & \multicolumn{2}{c}{1.5} & \multicolumn{2}{c}{4.4} & \multicolumn{2}{c}{7.4} & \multicolumn{2}{c}{75.0} & \multicolumn{2}{c}{11.9} \\
Link update per session (ms) & \multicolumn{2}{c}{1.2} & \multicolumn{2}{c}{0.8} & \multicolumn{2}{c}{1.1} & \multicolumn{2}{c}{8.5} & \multicolumn{2}{c}{5.2} \\
Link rebuild per history (ms) & \multicolumn{2}{c}{42.9} & \multicolumn{2}{c}{124.4} & \multicolumn{2}{c}{215.8} & \multicolumn{2}{c}{2,889.1} & \multicolumn{2}{c}{416.6} \\
R@30 with link updates & \multicolumn{2}{c}{0.647} & \multicolumn{2}{c}{0.436} & \multicolumn{2}{c}{0.308} & \multicolumn{2}{c}{0.195} & \multicolumn{2}{c}{0.365} \\
\bottomrule
\end{tabular*}
\end{table*}

The strongest baselines show why semantic and structural retrieval are both needed. HippoRAG links turns through the phrases they share and has the highest recall among the baselines at 30 and 50 turns. It needs two LLM calls per turn, however, and scores each turn without its context. Its reader sees only five turns. It does well on open-domain questions but loses when the evidence is spread over many turns, as in multi-hop questions and summarization. HyperMem groups turns into episodes and topics. It returns whole episodes, so the first source appears late, with the lowest MRR on LoCoMo, and it scores clearly lower than SparseMem on single-hop questions. AgentMemRec has a strong trained ranker, but it only reorders candidates that already match the question. It does best on information extraction and single-hop questions. At 50 turns, it recalls about as much evidence as direct search with our encoder (Table~\ref{tab:representation}). SparseMem recalls far more, with a significant gain from structural information (Table~\ref{tab:ablations}).

In retrieval, SparseMem has the highest MRR on LoCoMo and BEAM 100K and significantly higher recall than every baseline at every depth. It also has the highest recall at every length of BEAM and at 50 turns on both versions of LongMemEval. Mem0 and Graphiti retrieve extracted facts, and several facts can come from the same turn, so a longer list adds few new turns.

Table~\ref{tab:indirect} reports the recall of indirect evidence for SparseMem and three baselines: HippoRAG, which has the highest recall at 50 turns among the baselines, and SGMem and EdgeMem, which build structure without LLM calls. HippoRAG finds more than half of this evidence on both benchmarks, but it extracts its structure with an LLM. SGMem and EdgeMem find less than half, because SGMem matches sentences without their context and EdgeMem needs exact words from the question. Both also recall less evidence overall than AgentMemRec, which ranks each turn individually (Table~\ref{tab:retrieval_main}). SparseMem needs no LLM calls either, yet it finds the most indirect evidence on both benchmarks.

On LongMemEval, SparseMem is comparable to AgentMemRec, the strongest baseline, because the evidence in this benchmark is easy to recall and leaves little room for improvement. Most sessions are unrelated to the question, so few turns distract from the evidence, and even BM25 recalls most of it (Table~\ref{tab:longmemeval}). AgentMemRec, whose ranker is trained on labels from this benchmark, already finds nearly all of it. SparseMem reaches this level without such training, and it leads at 30 and 50 turns on the longer version, where more turns compete with the evidence. Since both methods give the reader most of the evidence, their answers do not differ significantly in quality.

Better retrieval does not by itself give better answers. The lead of SparseMem on BEAM is much wider in recall than in answer quality, and on LoCoMo the same turns give significantly better answers once context organization arranges them (Section~\ref{sec:ablation}). Turning a lead in retrieval into a lead in answers also requires a well-organized context.

\subsection{Ablation Study (RQ2)}
\label{sec:ablation}

Table~\ref{tab:ablations} disables one component of SparseMem at a time. All three retrieval components significantly improve recall at 50 turns on both benchmarks. Structural information acts mainly on indirect evidence, whose recall falls further without it than the recall of all evidence. MRR, in contrast, is slightly higher without it. The benefit therefore lies in more complete evidence, not in an earlier first hit.

Structural retrieval uses this information in two steps that complement each other. Associative retrieval widens the evidence. Its ranking alone, in the row without contextual matching, recalls more evidence at 30 and 50 turns on both benchmarks than direct search with the same encoder (SparseUp v2 in Table~\ref{tab:representation}). Its MRR is lower, however, so the wider evidence comes at the cost of a less precise order. Contextual matching then scores every turn again together with its neighbors, which restores the order and adds further evidence. It has the largest effect on retrieval and significantly improves every retrieval metric on both benchmarks.

Associative retrieval matters mainly on BEAM 100K, where recall falls significantly at both depths without it. This costs more than removing all relations, because the final ranking then also loses direct search, from which associative retrieval starts. On LoCoMo, contextual matching alone already finds most sources, so the loss at 50 turns is significant but small.

These gains carry over to the answers only in part. On LoCoMo, every component raises the answer score, significantly so for contextual matching and context organization. Context organization leaves retrieval unchanged, yet its removal lowers the LoCoMo answers the most. On BEAM 100K, the differences in answer score are not significant, including the slightly higher score without associative retrieval. The reader receives only 30 user turns there, and at 30 turns structural information adds less recall than at 50. A study of entity graphs on LoCoMo~\cite{sun2026entitymemory} also finds higher evidence recall without a clear gain in answers. The retrieval results thus demonstrate the effectiveness of the components, while answer quality also depends on how the evidence is organized.

\begin{figure*}[!t]
\centering
\includegraphics[width=\textwidth]{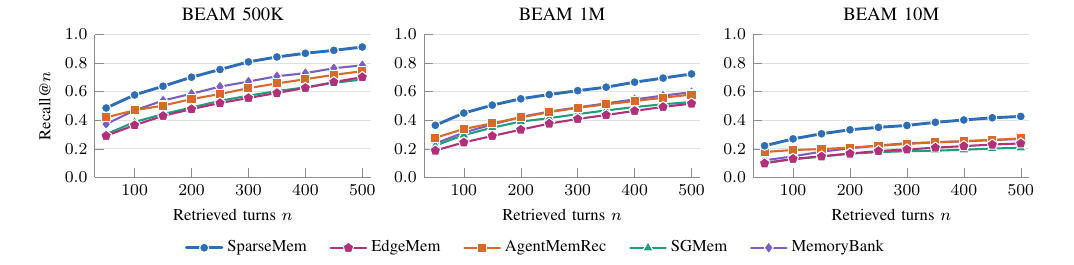}
\caption{Recall at different retrieval depths on BEAM histories of 500K, 1M and 10M tokens.}
\label{fig:depth}
\end{figure*}
\begin{table*}[!t]
\centering
\caption{Serial LLM time, wall time and reader input on LoCoMo and BEAM 100K. Wall build times include waiting for API rate limits and are given for reference. Build costs are per history, and search costs and reader tokens are per question. $N$ counts turns, $P$ pairs, $S$ summaries, $C_q$ query chunks and $U$ edge operations. $E$, $X$ and $J$ count episodes, extractions and topic matches.}
\label{tab:construction_cost}
\begin{tabular*}{\textwidth}{@{\extracolsep{\fill}}lccrrrrrrrr@{}}
\toprule
& \multicolumn{2}{c}{LLM calls} & \multicolumn{2}{c}{LLM build (min)} & \multicolumn{2}{c}{Wall build (min)} & \multicolumn{2}{c}{Wall search (s)} & \multicolumn{2}{c}{Reader tokens} \\
\cmidrule(lr){2-3}\cmidrule(lr){4-5}\cmidrule(lr){6-7}\cmidrule(lr){8-9}\cmidrule(lr){10-11}
Method & Build & Search & LoCoMo & BEAM & LoCoMo & BEAM & LoCoMo & BEAM & LoCoMo & BEAM \\
\midrule
MemoryBank (2024) & $0$ & $0$ & 0.000 & 0.000 & 0.089 & 0.426 & 0.062 & 2.378 & 289 & 2,945 \\
HippoRAG (2024) & $2N$ & $0$ & 32.727 & 24.740 & 66.070 & 39.622 & 1.040 & 4.470 & 269 & 2,775 \\
Graphiti (2025) & $O(N+U)$ & $0$ & 40.092 & 54.251 & 119.106 & 67.538 & 1.023 & 0.118 & 158 & 232 \\
A-MEM (2025) & $2N$ & $0$ & 60.575 & 31.141 & 103.912 & 47.618 & 0.008 & 0.011 & 763 & 2,991 \\
Mem0 (2025) & $N$ & $0$ & 17.150 & 15.776 & 41.246 & 16.544 & 0.865 & 0.086 & 412 & 620 \\
LIGHT (2025) & $2P+S$ & $C_q$ & 19.087 & 22.098 & 27.600 & 21.950 & 30.041 & 93.593 & 8,215 & 11,598 \\
SGMem (2025) & $0$ & $0$ & 0.000 & 0.000 & 0.004 & 0.020 & 0.009 & 0.010 & 967 & 14,380 \\
MAGMA (2026) & $2N$ & $0$ & 46.961 & 29.283 & 113.965 & 50.958 & 2.559 & 1.816 & 1,673 & 11,756 \\
HyperMem (2026) & $O(N+E+X+J)$ & $0$ & 124.281 & 106.401 & 201.459 & 144.197 & 0.224 & 0.184 & 9,530 & 7,076 \\
AgentMemRec (2026) & $0$ & $0$ & 0.000 & 0.000 & 0.032 & 0.126 & 0.132 & 0.487 & 2,591 & 2,663 \\
EdgeMem (2026) & $0$ & $0$ & 0.000 & 0.000 & 0.019 & 0.139 & 0.006 & 0.007 & 771 & 2,925 \\
\midrule
SparseMem & $\mathbf{0}$ & $\mathbf{0}$ & 0.000 & 0.000 & 0.109 & 0.029 & 0.065 & 0.018 & 3,547 & 4,175 \\
\bottomrule
\end{tabular*}
\end{table*}

Table~\ref{tab:representation} evaluates the sparse representation on its own. Under direct search, SparseUp v2 recalls more evidence at 30 and 50 turns than BM25 and BGE-M3 on both benchmarks. BM25 needs the exact words of the question, whereas the sparse encoder also activates related units. Compared with BGE-M3, recall and answers are clearly better on LoCoMo and similar on BEAM 100K. There, BGE-M3 and all five sparse encoders recall similar amounts of evidence at 50 turns, so a better encoder alone does not close the gap to SparseMem. SparseMem uses the same encoder as the SparseUp v2 row but also the structure that its units expose, and it recalls far more evidence on both benchmarks. This shows that sparse representation alone contributes to the performance, while our proposed workflow boosts it to the state-of-the-art performance by extracting both semantic and structural information with the sparse representation. 

Table~\ref{tab:representation} also supports the generality of SparseMem. Both memories use whatever semantic units the encoder activates, so the encoder can be switched without changing any other part. We test five sparse encoders from two model families, three SPLADE models~\cite{formal2022distillation,formal2021spladev2,lassance2024spladev3} and two versions of SparseUp~\cite{formal2026sparseup}. On both benchmarks, all five recall more evidence at 30 and 50 turns than BM25, and on LoCoMo they also give better answers. SparseMem therefore relies on a general property of learned sparse representations, namely that related texts activate the same units even when their words differ, and not on one particular encoder. It can use other sparse encoders without a change of its design.

\subsection{Performance on Extremely Long Contexts (RQ3)}
\label{sec:beam_full}

An agent that runs for months accumulates far more history than a reader can take in. At 10M tokens, a BEAM history averages 20,870 turns, and the reader of SparseMem sees only 30 of them, or 0.14\%. We compare the methods that build memory without LLM calls at every BEAM length, within the reader's budget (Table~\ref{tab:beam_full}) and at up to 500 turns (Fig.~\ref{fig:depth}).

SparseMem has the highest recall at every length and every depth. Recall falls for all methods as the history grows because more turns compete for the same places, but the relative lead of SparseMem over AgentMemRec at 30 turns is larger at 1M and 10M than at 100K. Beyond the reader's budget, the methods separate further. AgentMemRec is the best baseline at small depths, but its ranker cannot add turns that the initial match misses, and MemoryBank catches up with it or overtakes it by 500 turns. SparseMem instead keeps finding sources, and at all three lengths its lead over AgentMemRec is wider at 500 turns than at 50.

SparseMem also has the highest answer score at every length, and its lead over all 2,000 questions is significant against each of the four methods ($p\leq 0.004$). As in the previous sections, the gain in retrieval carries over to the answers only in part. At 10M, SparseMem finds more than twice as many sources within 500 turns as within 30. Much of the evidence it finds therefore lies beyond the reader's budget, and its lead in answer quality is smallest at this length. In extremely long contexts, the answers are limited by how much the reader can take in as well as by retrieval.

\subsection{Efficiency Analysis (RQ4)}
\label{sec:cost}

Table~\ref{tab:construction_cost} compares the cost of all methods on LoCoMo and BEAM 100K. Table~\ref{tab:beam_full} extends the LLM build cost to every length of BEAM and shows how the cost of SparseMem grows with the history. We time SparseMem serially on one GPU, from the raw turns to the reader input. The wall build time of the LLM-based methods contains the waiting caused by the rate limits of the API, so it depends on the service as well as on the method. For a fair comparison, we therefore use the serial LLM time that each method needs without this waiting, and we report the wall build time only for reference. The serial LLM time is the number of LLM calls that a method would need for the full dataset times a unified time per call. We fit this time per call once for each LLM and use it for all methods. It has a fixed part and a part that grows with the length of the output, and it averages 3.7 seconds. The input length, which reaches about 9,700 tokens in the observed calls, has no measurable effect on it. The fit follows the 10th percentile of the observed durations, which represents requests with little waiting. The wall build times of HippoRAG and LIGHT are converted to serial time.

Under the serial LLM time, SparseMem builds memory 150 to 3,600 times faster than the seven LLM-based methods. This time covers only their LLM calls, while the time of SparseMem covers its whole pipeline. Under the wall build time, the difference is 250 to 4,900 times. These methods send the whole history to an LLM, and those that also connect or merge what they extract, such as Graphiti and HyperMem, need further calls. SparseMem needs only a few passes of a small encoder, and building the sparse adjacency then takes well under a second up to 1M tokens (link rebuild in Table~\ref{tab:beam_full}). SparseMem thus resolves the trade-off described in Section~\ref{sec:intro}. It recalls more evidence than every LLM-based method (Table~\ref{tab:retrieval_main}) and builds memory within seconds on both benchmarks, like the other methods without LLM calls. Search is also fast, and only A-MEM, SGMem and EdgeMem are faster on both datasets. It remains fast as the history grows (Table~\ref{tab:beam_full}). From 100K to 10M tokens, the search time increases by only about half, because the time to encode the question does not depend on the history. The memory also grows more slowly than the history.

The reader input is also moderate, which limits the cost of an answer. All methods with shorter inputs score lower. HyperMem reads 2.7 times as many tokens on LoCoMo, and four methods read 1.7 to 3.4 times as many on BEAM.

The memory also has to grow with the conversation. New turns change the unit frequencies in Eq.~\ref{eq:band}, so earlier links can change. We compare rebuilding the sparse adjacency with an incremental update that links only the turns of a new session and leaves earlier links unchanged. The update takes less than 10 milliseconds on average at every length, far less than the rebuild, and recall at 30 turns changes by less than 0.01 (Table~\ref{tab:beam_full}). The sparse adjacency can thus be updated after each session at almost no cost.

\section{Limitations}
\label{sec:limitations}

SparseMem uses its sparse encoder as released. The encoder is trained for general text retrieval and is not fine-tuned for memory, so its semantic units are not yet optimized for the connections that matter in long-term conversations, such as those between turns about the same person, event or plan. In future work, we will collect datasets of long-term conversations and train the sparse representation on them so that it forms semantic connections better suited to memory.

The build time of the LLM-based methods depends on the API as well as on the method. We compute their serial LLM time from the number of calls and a unified time per call, so it approximates the time a particular deployment would take. The wall build time leads to the same conclusion, and a locally hosted LLM would allow an even more precise comparison.

\section{Conclusion}
\label{sec:conclusion}

This paper presents SparseMem, a lightweight method that builds and searches conversational memory without LLM calls. Its central idea is that one learned sparse representation supplies both semantic and structural information. The semantic units of the turns form a semantic memory that a question searches directly. The distinctive units that turns share and the conversation order form a structural memory, which captures long-range and local relations between turns. Associative retrieval and local contextual matching follow these relations to indirect evidence that semantic retrieval misses, and context organization arranges it within the reader's budget.

On LoCoMo and BEAM, SparseMem outperforms state-of-the-art memory methods in both evidence recall and answer quality, and it performs comparably to them on LongMemEval. It also builds memory orders of magnitude faster than LLM-based methods. The recall lead on BEAM holds up to 10M tokens, and the design is not tied to one particular sparse encoder. The results also show that a lead in retrieval carries over to the answers only in part, which makes organizing the evidence for the reader an important problem of its own. In future work, we plan to train the sparse representation on long-term conversations so that both search and structure build on semantic units learned for memory.

\section*{Acknowledgments}
Claude (Anthropic) and Codex (OpenAI) were used to help polish the text written by the authors. All content was reviewed by the authors, who take full responsibility for it.

\bibliographystyle{IEEEtran}
\bibliography{custom}

\begin{thebibliography}{10}
\providecommand{\url}[1]{#1}
\csname url@samestyle\endcsname
\providecommand{\newblock}{\relax}
\providecommand{\bibinfo}[2]{#2}
\providecommand{\BIBentrySTDinterwordspacing}{\spaceskip=0pt\relax}
\providecommand{\BIBentryALTinterwordstretchfactor}{4}
\providecommand{\BIBentryALTinterwordspacing}{\spaceskip=\fontdimen2\font plus
\BIBentryALTinterwordstretchfactor\fontdimen3\font minus
  \fontdimen4\font\relax}
\providecommand{\BIBforeignlanguage}[2]{{%
\expandafter\ifx\csname l@#1\endcsname\relax
\typeout{** WARNING: IEEEtran.bst: No hyphenation pattern has been}%
\typeout{** loaded for the language `#1'. Using the pattern for}%
\typeout{** the default language instead.}%
\else
\language=\csname l@#1\endcsname
\fi
#2}}
\providecommand{\BIBdecl}{\relax}
\BIBdecl

\bibitem{agentmemrec2026}
X.~Zhang and W.~Sun, ``Agent memory as recommendation: Recommender-system
  design for long-term memory of {LLM} agents,'' \emph{arXiv preprint
  arXiv:2610.34673}, 2026.

\bibitem{zhong2024}
W.~Zhong, L.~Guo, Q.~Gao, H.~Ye, and Y.~Wang, ``{MemoryBank}: Enhancing large
  language models with long-term memory,'' in \emph{Proc. AAAI Conference on
  Artificial Intelligence}, vol.~38, no.~17, 2024, pp. 19\,724--19\,731.

\bibitem{chhikara2025mem0}
P.~Chhikara, D.~Khant, S.~Aryan, T.~Singh, and D.~Yadav, ``{Mem0}: Building
  production-ready {AI} agents with scalable long-term memory,'' in \emph{Proc.
  28th European Conference on Artificial Intelligence}, 2025, pp. 2993--3000.

\bibitem{maharana2024locomo}
A.~Maharana, D.-H. Lee, S.~Tulyakov, M.~Bansal, F.~Barbieri, and Y.~Fang,
  ``Evaluating very long-term conversational memory of {LLM} agents,'' in
  \emph{Proc. 62nd Annual Meeting of the Association for Computational
  Linguistics (Volume 1: Long Papers)}, 2024, pp. 13\,851--13\,870.

\bibitem{tavakoli2025beam}
M.~Tavakoli, A.~Salemi, C.~Ye, M.~Abdalla, H.~Zamani, and J.~R. Mitchell,
  ``Beyond a million tokens: Benchmarking and enhancing long-term memory in
  {LLMs},'' in \emph{International Conference on Learning Representations},
  2026, pp. 133\,343--133\,429.

\bibitem{gutierrez2024hipporag}
B.~Jim{\'e}nez~Guti{\'e}rrez, Y.~Shu, Y.~Gu, M.~Yasunaga, and Y.~Su,
  ``{HippoRAG}: Neurobiologically inspired long-term memory for large language
  models,'' in \emph{Advances in Neural Information Processing Systems},
  vol.~37, 2024, pp. 59\,532--59\,569.

\bibitem{sarthi2024raptor}
P.~Sarthi, S.~Abdullah, A.~Tuli, S.~Khanna, A.~Goldie, and C.~D. Manning,
  ``{RAPTOR}: Recursive abstractive processing for tree-organized retrieval,''
  in \emph{International Conference on Learning Representations}, 2024, pp.
  32\,628--32\,649.

\bibitem{xu2025amem}
W.~Xu, Z.~Liang, K.~Mei, H.~Gao, J.~Tan, and Y.~Zhang, ``{A-MEM}: Agentic
  memory for {LLM} agents,'' in \emph{Advances in Neural Information Processing
  Systems}, vol.~38, 2025, pp. 20\,004--20\,031.

\bibitem{yue2026hypermem}
J.~Yue, C.~Hu, J.~Sheng, Z.~Zhou, W.~Zhang, T.~Liu, L.~Guo, and Y.~Deng,
  ``{HyperMem}: Hypergraph memory for long-term conversations,'' in \emph{Proc.
  64th Annual Meeting of the Association for Computational Linguistics (Volume
  1: Long Papers)}, 2026, pp. 35\,237--35\,254.

\bibitem{wu2025sgmem}
Y.~Wu, Y.~Zhang, S.~Liang, and Y.~Liu, ``{SGMem}: Sentence graph memory for
  long-term conversational agents,'' \emph{arXiv preprint arXiv:2509.21212},
  2025.

\bibitem{cui2026edgemem}
Z.~Cui, J.~Cao, Z.~Wen, B.~Yuan, J.~Feng, and S.~Chen, ``{EdgeMem}: {LLM}-free
  agent memory construction and retrieval via evidence-preserving multi-anchor
  hypergraph,'' \emph{arXiv preprint arXiv:2609.05553}, 2026.

\bibitem{formal2026sparseup}
T.~Formal, P.~Erbacher, C.~Rulli, and P.~R. Moura~Junior, ``{SPARSEUP}: Towards
  better recipes for training modern learned sparse retrievers,'' \emph{arXiv
  preprint arXiv:2611.09680}, 2026.

\bibitem{ghinassi2024recent}
I.~Ghinassi, L.~Wang, C.~Newell, and M.~Purver, ``Recent trends in linear text
  segmentation: {A} survey,'' in \emph{Findings of the Association for
  Computational Linguistics: EMNLP 2024}, 2024, pp. 3084--3095.

\bibitem{bruch2024seismicwave}
S.~Bruch, F.~M. Nardini, C.~Rulli, and R.~Venturini, ``Pairing clustered
  inverted indexes with {kNN} graphs for fast approximate retrieval over
  learned sparse representations,'' in \emph{Proc. 33rd ACM International
  Conference on Information and Knowledge Management}, 2024, pp. 3642--3646.

\bibitem{wu2024longmemeval}
D.~Wu, H.~Wang, W.~Yu, Y.~Zhang, K.-W. Chang, and D.~Yu, ``{LongMemEval}:
  Benchmarking chat assistants on long-term interactive memory,'' in
  \emph{International Conference on Learning Representations}, 2025, pp.
  86\,809--86\,836.

\bibitem{xu2022goldfish}
J.~Xu, A.~Szlam, and J.~Weston, ``Beyond goldfish memory: Long-term open-domain
  conversation,'' in \emph{Proc. 60th Annual Meeting of the Association for
  Computational Linguistics (Volume 1: Long Papers)}, 2022, pp. 5180--5197.

\bibitem{bae2022keep}
S.~Bae, D.~Kwak, S.~Kang, M.~Y. Lee, S.~Kim, Y.~Jeong, H.~Kim, S.-W. Lee,
  W.~Park, and N.~Sung, ``Keep me updated! {Memory} management in long-term
  conversations,'' in \emph{Findings of the Association for Computational
  Linguistics: EMNLP 2022}, 2022, pp. 3769--3787.

\bibitem{zhang2024memorysurvey}
Z.~Zhang, Q.~Dai, X.~Bo, C.~Ma, R.~Li, X.~Chen, J.~Zhu, Z.~Dong, and J.-R. Wen,
  ``A survey on the memory mechanism of large language model-based agents,''
  \emph{ACM Transactions on Information Systems}, vol.~43, no.~6, pp. 1--47,
  2025.

\bibitem{park2023}
J.~S. Park, J.~O'Brien, C.~J. Cai, M.~R. Morris, P.~Liang, and M.~S. Bernstein,
  ``Generative agents: Interactive simulacra of human behavior,'' in
  \emph{Proc. 36th Annual ACM Symposium on User Interface Software and
  Technology}, 2023, pp. 1--22.

\bibitem{packer2023memgpt}
C.~Packer, S.~Wooders, K.~Lin, V.~Fang, S.~G. Patil, I.~Stoica, and J.~E.
  Gonzalez, ``{MemGPT}: Towards {LLMs} as operating systems,'' \emph{arXiv
  preprint arXiv:2310.08560}, 2023.

\bibitem{orogat2026memorydb}
A.~Orogat and E.~Mansour, ``Is agent memory a database? {Rethinking} data
  foundations for long-term {AI} agent memory,'' \emph{arXiv preprint
  arXiv:2605.26252}, 2026.

\bibitem{li2026agenticmemory}
G.~Li, J.~Tian, and X.~Zhou, ``Data management for agentic memory: Foundations,
  systems, and challenges,'' \emph{Proc. VLDB Endowment}, vol.~19, no.~12, pp.
  4888--4892, 2026.

\bibitem{wu2026memoryera}
Y.~Wu, T.~Lin, Y.~Zhou, F.~Zhang, Q.~Guo, X.~Zhou, S.~Wang, X.~Liu, Y.~Ma, and
  Y.~Fang, ``Memory in the {LLM} era: Modular architectures and strategies in a
  unified framework,'' \emph{arXiv preprint arXiv:2604.01707}, 2026.

\bibitem{fu2026vikingmem}
J.~Fu, J.~Chen, M.~Wang, A.~He, M.~Sheng, X.~Ke, Y.~Zhu, and Y.~Gao,
  ``{VikingMem}: A memory base management system for stateful {LLM}-based
  applications,'' \emph{Proc. VLDB Endowment}, vol.~19, no.~12, pp. 4344--4357,
  2026.

\bibitem{derehag2026smartsearch}
J.~Derehag, C.~Calva, and T.~Ghiurau, ``{SmartSearch}: How ranking beats
  structure for conversational memory retrieval,'' \emph{arXiv preprint
  arXiv:2603.15599}, 2026.

\bibitem{peng2024graphrag}
B.~Peng, Y.~Zhu, Y.~Liu, X.~Bo, H.~Shi, C.~Hong, Y.~Zhang, and S.~Tang, ``Graph
  retrieval-augmented generation: A survey,'' \emph{ACM Transactions on
  Information Systems}, vol.~44, no.~2, pp. 1--52, 2025.

\bibitem{edge2024graphrag}
D.~Edge, H.~Trinh, N.~Cheng, J.~Bradley, A.~Chao, A.~Mody, S.~Truitt,
  D.~Metropolitansky, R.~O. Ness, and J.~Larson, ``From local to global: A
  graph {RAG} approach to query-focused summarization,'' \emph{arXiv preprint
  arXiv:2404.16130}, 2024.

\bibitem{guo2024lightrag}
Z.~Guo, L.~Xia, Y.~Yu, T.~Ao, and C.~Huang, ``{LightRAG}: Simple and fast
  retrieval-augmented generation,'' in \emph{Findings of the Association for
  Computational Linguistics: EMNLP 2025}, 2025, pp. 10\,746--10\,761.

\bibitem{gutierrez2025}
B.~Jim{\'e}nez~Guti{\'e}rrez, Y.~Shu, W.~Qi, S.~Zhou, and Y.~Su, ``From {RAG}
  to memory: Non-parametric continual learning for large language models,'' in
  \emph{Proc. 42nd International Conference on Machine Learning}, vol. 267,
  2025, pp. 21\,497--21\,515.

\bibitem{rasmussen2025zep}
P.~Rasmussen, P.~Paliychuk, T.~Beauvais, J.~Ryan, and D.~Chalef, ``Zep: A
  temporal knowledge graph architecture for agent memory,'' \emph{arXiv
  preprint arXiv:2501.13956}, 2025.

\bibitem{jiang2026magma}
D.~Jiang, Y.~Li, G.~Li, and B.~Li, ``{MAGMA}: A multi-graph based agentic
  memory architecture for {AI} agents,'' in \emph{Proc. 64th Annual Meeting of
  the Association for Computational Linguistics (Volume 1: Long Papers)}, 2026,
  pp. 36\,848--36\,865.

\bibitem{huang2025licomemory}
Z.~Huang, Z.~Tian, Q.~Guo, F.~Zhang, Y.~Zhou, D.~Jiang, Z.~Xie, and X.~Zhou,
  ``{LiCoMemory}: Lightweight and cognitive agentic memory for efficient
  long-term reasoning,'' in \emph{Findings of the Association for Computational
  Linguistics: ACL 2026}, 2026, pp. 36\,842--36\,858.

\bibitem{jiang2026synapse}
H.~Jiang, J.~Chen, Y.~Pan, L.~Chen, W.~You, Y.~Zhou, R.~Zhang, Y.~Abate, and
  T.~Liu, ``{SYNAPSE}: Empowering {LLM} agents with episodic-semantic memory
  via spreading activation,'' in \emph{Findings of the Association for
  Computational Linguistics: ACL 2026}, 2026, pp. 22\,020--22\,036.

\bibitem{zhou2026explicit}
Y.~Zhou, S.~Wang, B.~Koopman, and G.~Zuccon, ``Do conversational agents need
  explicit memory? {A} controlled comparison with raw-history retrieval,''
  \emph{arXiv preprint arXiv:2610.24671}, 2026.

\bibitem{zhuang2025linearrag}
L.~Zhuang, S.~Chen, Y.~Xiao, H.~Zhou, Y.~Zhang, H.~Chen, Q.~Zhang, and
  X.~Huang, ``{LinearRAG}: Linear graph retrieval augmented generation on
  large-scale corpora,'' in \emph{International Conference on Learning
  Representations}, 2026, pp. 147\,053--147\,075.

\bibitem{wang2025sprig}
Q.~Wang, ``Democratizing {GraphRAG}: Linear, {CPU}-only graph retrieval for
  multi-hop {QA},'' \emph{arXiv preprint arXiv:2602.23372}, 2025.

\bibitem{xiao2026zeromem}
Y.~Xiao, Z.~Zhu, Y.~Zhang, J.~Chen, Z.~Hong, L.~Zhuang, Q.~Zhang, S.~Chen,
  X.~Ouyang, L.~Ren, and X.~Huang, ``{Zero-Mem}: Zero-token memory operations
  for {LLM} agents,'' \emph{arXiv preprint arXiv:2607.29377}, 2026.

\bibitem{hu2026memorygraphs}
S.~Hu, Y.~Wei, J.~Ran, X.~Han, Z.~Yao, H.~Wang, R.~Chen, and L.~Zou, ``Does
  memory need graphs? {A} unified framework and empirical analysis for
  long-term dialog memory,'' in \emph{Proc. 64th Annual Meeting of the
  {A}ssociation for {C}omputational {L}inguistics (Volume 1: Long Papers)},
  2026, pp. 26\,758--26\,782.

\bibitem{formal2021splade}
T.~Formal, B.~Piwowarski, and S.~Clinchant, ``{SPLADE}: Sparse lexical and
  expansion model for first stage ranking,'' in \emph{Proc. 44th International
  ACM SIGIR Conference on Research and Development in Information Retrieval},
  2021, pp. 2288--2292.

\bibitem{formal2021spladev2}
T.~Formal, C.~Lassance, B.~Piwowarski, and S.~Clinchant, ``{SPLADE} v2: Sparse
  lexical and expansion model for information retrieval,'' \emph{arXiv preprint
  arXiv:2109.10086}, 2021.

\bibitem{robertson2009bm25}
S.~Robertson and H.~Zaragoza, ``The probabilistic relevance framework: {BM25}
  and beyond,'' \emph{Foundations and Trends in Information Retrieval}, vol.~4,
  no. 1--2, pp. 1--174, 2009.

\bibitem{nguyen2023lsr}
T.~Nguyen, S.~MacAvaney, and A.~Yates, ``A unified framework for learned sparse
  retrieval,'' in \emph{Advances in Information Retrieval}, 2023, pp. 101--116.

\bibitem{lehai2023cosplade}
N.~{Le Hai}, T.~Gerald, T.~Formal, J.-Y. Nie, B.~Piwowarski, and L.~Soulier,
  ``{CoSPLADE}: Contextualizing {SPLADE} for conversational information
  retrieval,'' in \emph{Advances in Information Retrieval}, 2023, pp. 537--552.

\bibitem{crestani1997spreading}
F.~Crestani, ``Application of spreading activation techniques in information
  retrieval,'' \emph{Artificial Intelligence Review}, vol.~11, no.~6, pp.
  453--482, 1997.

\bibitem{macavaney2022gar}
S.~MacAvaney, N.~Tonellotto, and C.~Macdonald, ``Adaptive re-ranking with a
  corpus graph,'' in \emph{Proc. 31st ACM International Conference on
  Information and Knowledge Management}, 2022, pp. 1491--1500.

\bibitem{sparckjones1972idf}
K.~{Sp{\"a}rck Jones}, ``A statistical interpretation of term specificity and
  its application in retrieval,'' \emph{Journal of Documentation}, vol.~28,
  no.~1, pp. 11--21, 1972.

\bibitem{cormack2009rrf}
G.~V. Cormack, C.~L.~A. Clarke, and S.~Buettcher, ``Reciprocal rank fusion
  outperforms {Condorcet} and individual rank learning methods,'' in
  \emph{Proc. 32nd International ACM SIGIR Conference on Research and
  Development in Information Retrieval}, 2009, pp. 758--759.

\bibitem{gunther2024late}
M.~G{\"u}nther, I.~Mohr, D.~J. Williams, B.~Wang, and H.~Xiao, ``Late chunking:
  Contextual chunk embeddings using long-context embedding models,''
  \emph{arXiv preprint arXiv:2409.04701}, 2024.

\bibitem{conti2025context}
M.~Conti, M.~Faysse, G.~Viaud, A.~Bosselut, C.~Hudelot, and P.~Colombo,
  ``Context is gold to find the gold passage: Evaluating and training
  contextual document embeddings,'' in \emph{Proc. 2025 Conference on Empirical
  Methods in Natural Language Processing}, 2025, pp. 22\,594--22\,608.

\bibitem{liu2024}
N.~F. Liu, K.~Lin, J.~Hewitt, A.~Paranjape, M.~Bevilacqua, F.~Petroni, and
  P.~Liang, ``Lost in the middle: How language models use long contexts,''
  \emph{Transactions of the Association for Computational Linguistics},
  vol.~12, pp. 157--173, 2024.

\bibitem{chen2024m3}
J.~Chen, S.~Xiao, P.~Zhang, K.~Luo, D.~Lian, and Z.~Liu, ``{M3-Embedding}:
  Multi-linguality, multi-functionality, multi-granularity text embeddings
  through self-knowledge distillation,'' in \emph{Findings of the Association
  for Computational Linguistics: ACL 2024}, 2024, pp. 2318--2335.

\bibitem{sun2026entitymemory}
S.~Sun, ``Entity-memory graph retrieval improves evidence coverage in
  long-conversation question answering,'' \emph{arXiv preprint
  arXiv:2608.27925}, 2026.

\bibitem{formal2022distillation}
T.~Formal, C.~Lassance, B.~Piwowarski, and S.~Clinchant, ``From distillation to
  hard negative sampling: Making sparse neural {IR} models more effective,'' in
  \emph{Proc. 45th International ACM SIGIR Conference on Research and
  Development in Information Retrieval}, 2022, pp. 2353--2359.

\bibitem{lassance2024spladev3}
C.~Lassance, H.~D{\'e}jean, T.~Formal, and S.~Clinchant, ``{SPLADE-v3}: New
  baselines for {SPLADE},'' \emph{arXiv preprint arXiv:2403.06789}, 2024.

\end{thebibliography}

\vfill

\end{document}